\PassOptionsToClass{12pt}{jmlr}
\documentclass[pmlr]{jmlr}
\jmlrproceedings{}{}\jmlrvolume{}\jmlryear{2026}\jmlrworkshop{Preprint, December 15, 2026}
\usepackage[T1]{fontenc}
\usepackage{times}
\usepackage{mathtools,booktabs,enumitem}
\newcommand{\cH}{\mathcal H}
\newcommand{\cC}{\mathcal C}
\newcommand{\cP}{\mathcal P}
\newcommand{\E}{\mathbb E}
\newcommand{\one}{\mathbf 1}
\newcommand{\VC}{\operatorname{VC}}
\newcommand{\dom}{\operatorname{dom}}
\newcommand{\lnp}{\ln_{+}}
\newcommand{\B}[2]{B(#1,#2)}
\newcommand{\abs}[1]{\lvert #1\rvert}

\title[Length-Sensitive Sample Compression]{Length-Sensitive Sample Compression\\ for Finite VC Classes}

\author{\Name{Jianghong Zhou} \Email{\normalfont\small\href{mailto:zhoujianghong232@gmail.com}{\textcolor{black}{zhoujianghong232@gmail.com}}}\\
 \Name{Hao Rong}\\
 \Name{Chen Lin}}
\hypersetup{pdfauthor={Jianghong Zhou, Hao Rong, Chen Lin},pdftitle={Length-Sensitive Sample Compression for Finite VC Classes}}
\begin{document}
\maketitle

\begin{abstract}
Let $\mathcal H$ be a binary class of VC dimension $d\ge 1$ on a domain of $n$ points. We construct one deterministic sample compression scheme that works for all sample lengths. It sends an unordered subset of the labeled sample with no side information. The reconstructor may predict outside the class. The worst-case size is $O(d\ln(2+\ln(n/d)))$. This bound is subquadratic in $d$ when $\ln\ln(en/d)=o(d)$. For a realizable sample of $m\ge 1$ distinct points, the size is at most
\[
 O\Bigl(\min\Bigl\{m,\ d\Bigl[1+\ln\frac{\ln(en/d)}{1+\max\{0,\ln(m/d)\}}\Bigr]\Bigr\}\Bigr).
\]
In particular, the size is $O_\gamma(d)$ when $m\ge d(n/d)^\gamma$ for fixed $0<\gamma\le 1$. The decoder needs no knowledge of $m$. The proof first counts successful keys of a fixed length using a minimax argument and then chooses a single decoding table for all lengths. We also show how to combine the finite-domain scheme with a second scheme using $k$ labeled points and $b$ auxiliary bits. Adapting Mergen's run pairing and Hall matching, we retain the first scheme's sample-by-sample size guarantee while imposing a cap of $9k+3b+3$ points with no auxiliary bits. We combine this construction with Li's theorem in Lean 4 to impose a simultaneous $O(d^2)$ cap. For $N$ hypotheses on an arbitrary domain we obtain $O(d[1+\max\{0,\ln(\ln(2N)/d)\}])$. A more general bound depends on the prior mass of the consistent hypotheses and the number of sample columns separated under that prior. The linear sample compression conjecture remains open.

\end{abstract}


\section{Introduction}\label{sec:intro}

A \emph{sample compression scheme} of size $k$ for a class $\cH\subseteq\{0,1\}^X$ consists of a
compressor, which maps every sample that is consistent with some hypothesis in $\cH$ to a subsample of
at most $k$ labeled examples, and a reconstructor, which maps such a subsample to a function
$X\to\{0,1\}$ that agrees with the whole original sample. \citet{LittlestoneWarmuth1986} introduced
the notion and showed that a scheme of size $k$ implies PAC learnability with sample complexity
governed by $k$. \citet{FloydWarmuth1995} asked whether, conversely, every class of VC dimension $d$
has a scheme of size $O(d)$; see also \citet{Warmuth2003}. This is the \emph{sample compression
conjecture}.

\paragraph{Known bounds.}
For a long time the general bounds depended on the sample or on the class. Boosting gives schemes of
size $O(d\log m)$ for samples of length $m$ \citep[see][]{MoranYehudayoff2016}.
\citet{MoranShpilkaWigdersonYehudayoff2015} obtained size $O(d2^{d}\log\log\abs{\cH})$ for finite
classes, using additional side information. \citet{MoranYehudayoff2016} proved the first bound that
depends on $d$ alone, $2^{O(d)}$. \citet{CaiEtAl2026} give a bound of $O(d^{2}\log^{2}d)$ examples with $O(d\log^{2}d)$ auxiliary bits.
Recent preprints give quadratic bounds in several models. \citet{HuangLu2026} and \citet{Li2026} bound the sum of the example and bit budgets by $O(d^2)$. \citet{YHuang2026} gives an unlabeled bound of the same order. See also \citet{Chernikov2026} for proper schemes of size $2^{O(d)}$. Our length-sensitive theorem is independent of these results. Section~\ref{sec:combine} uses Li's theorem to cap the length of a key while preserving the original guarantee on each sample. For special classes much more is known. Maximum classes have schemes of size exactly $d$ \citep{FloydWarmuth1995}, also unlabeled ones
\citep{KuzminWarmuth2007,RubinsteinRubinstein2012,ChalopinEtAl2022}, and classes of VC dimension
one have schemes of size one \citep[see][]{BenDavidLitman1998}. For general classes the linear
bound is open.

\paragraph{This paper.}
We return to bounds that are allowed to depend on the size of the domain and ask how small that
dependence can be made when the dependence on $d$ is required to be linear. Our output schemes use the following communication model.
\begin{itemize}[nosep,leftmargin=2em]
\item the message is an \emph{unordered} set of examples from the sample, with their true labels;
\item there are \emph{no side-information bits};
\item the reconstructor is one fixed map. It is not told the length of the sample, the sample domain
or any parameter chosen by the compressor;
\item every realizable finite sample (a partial function with a consistent hypothesis in $\cH$) must
be handled, and the output may lie outside $\cH$.
\end{itemize}
The key length is visible to the reconstructor. In the prior-dependent scheme its residue modulo $4$ selects one of three decoding rules. The finite-domain construction needs only one residue for compressed keys, a distinction we exploit in Section~\ref{sec:combine}. The table mode uses two extra points. Rounding up to the nearest-cell residue costs at most three points. Conditional majority can require one padding point after each mistake, as accounted for in Lemma~\ref{lem:modes}.

Our main result for finite domains is the following.

\begin{theorem}[Length-sensitive compression]\phantomsection\label{thm:finite}
Let $X$ be a set of $n<\infty$ points and let $\cH\subseteq\{0,1\}^{X}$ have VC dimension $d\ge1$.
For $1\le m\le n$ put
\[
 \xi(m)=\ln\frac{\ln(en/d)}{1+\lnp(m/d)}\;\ge 0 ,
\]
and let $k(m)$ be the least integer that is at least $128d(1+\xi(m))$ and congruent to $1$ modulo $4$.
There is a sample compression scheme $(\kappa,\rho)$ for $\cH$, with unordered labeled subsamples
and no side information, such that every realizable sample $s$ of $m$ distinct points satisfies
\[
 \abs{\kappa(s)}\le\min\{m,\;2k(m)-1\}
 =O\Bigl(\min\Bigl\{m,\ d\Bigl[1+\ln\frac{\ln(en/d)}{1+\lnp(m/d)}\Bigr]\Bigr\}\Bigr).
\]
More precisely, $\abs{\kappa(s)}\le k(m)+2$ whenever $m\ge 2k(m)$.
\end{theorem}

The following consequences are immediate; they all hold for the \emph{same} scheme.

\begin{corollary}\phantomsection\label{cor:regimes}
In the setting of Theorem~\ref{thm:finite}:
\begin{enumerate}[nosep,label=(\roman*),leftmargin=2.2em]
\item If $m\ge d(n/d)^{\gamma}$ for some $0<\gamma\le1$, then
$\abs{\kappa(s)}=O(d[1+\ln(1/\gamma)])$.
\item For all $m$, $\abs{\kappa(s)}=O(d\ln(2+\ln(en/d)))$. In particular the size is
$O(d\ln(2+d))$ whenever $n\le\exp(d^{O(1)})$, and it is $o(d^{2})$ whenever $\ln\ln(en/d)=o(d)$.
\end{enumerate}
\end{corollary}

\begin{proof}
For (i), write $\ell=\ln(n/d)$. Then $\xi(m)\le\ln\frac{1+\ell}{1+\gamma\ell}\le\ln(1/\gamma)$.
For (ii) use $\xi(m)\le\ln\ln(en/d)$.
\end{proof}

\paragraph{A simultaneous bound.}
Choosing between two decoders would normally require a tag. Proposition~\ref{prop:two} uses two otherwise available lengths to implement a second scheme with $k$ examples and $b$ side bits at a cost of at most $9k+3b+3$ examples. Every key selected by the finite-domain encoder still works. Thus one decoder realizes the pointwise minimum of our guarantee and this additional bound. Combining this construction with \citet{Li2026} gives Corollary~\ref{cor:both}. Even in the last row of Table~\ref{tab:regimes}, the same decoder achieves a quadratic bound on short samples and retains the sharper length-dependent bound on long ones. We use the pairing and matching method of \citet{Mergen2026}.

\paragraph{The short-sample regime.}
The factor $1+\xi(m)$ can still be large for samples of the lengths used in PAC learning. For example, if $d$ is fixed and $m/d=(\ln n)^c$ for fixed $c>0$, then
$\xi(m)=\ln\ln n-\ln\ln\ln n+O_c(1)$ as $n$ grows. The uniform bound in part (ii) applies in this regime. Part (i) gives a stronger guarantee when the sample covers a fixed fraction of the logarithmic range from $d$ to $n$.

Theorem~\ref{thm:finite} has a counterpart for arbitrary domains, obtained from the same two
technical results (it is not literally a generalization, because distinct coordinates of a finite
domain may carry identical columns). In it the uniform distribution on a
finite class is replaced by an arbitrary prior, and the length of the sample by the number of its
columns that the prior can tell apart. Let $\mu$ be a probability measure on $\cH$ for which all
events $\{h:h(x)=1\}$ are measurable, write $[s]=\{h\in\cH:s\subseteq h\}$, and let
\[
 \Delta(x,y)=\mu\{h: h(x)\ne h(y)\},\qquad \lambda_{d}(v)=1+\lnp(v/d).
\]
For a nonempty sample $s$ with $\alpha_s=\mu([s])>0$ and $0<\beta\le\alpha_s$ let $v_s(\beta)$ be the
largest $v\in\{1,\dots,\abs{s}\}$ for which the sample contains $v$ coordinates that pairwise satisfy
$\Delta(x,y)>\beta/(2v)$. (A single coordinate qualifies, so $v_s(\beta)\ge1$.)

\begin{theorem}[Prior mass and separated columns]\phantomsection\label{thm:prior}
Let $\cH\subseteq\{0,1\}^{X}$ be nonempty with $\VC(\cH)\le d$, $d\ge1$, on an arbitrary domain $X$,
and let $\mu$ be as above. For a nonempty sample $s$ with $\alpha_s>0$ and $0<\beta\le\alpha_s$ let
\[
 \xi_s(\beta)=\lnp\frac{\ln(2/\beta)}{d\,\lambda_{d}(v_s(\beta))},
\]
and let $k_s(\beta)$ be the least integer that is at least $128d(1+\xi_s(\beta))$ and congruent to
$1$ modulo~$4$. There is a sample compression scheme $(\kappa,\rho)$, depending only on
$(\cH,\mu,d)$, such that every such sample satisfies
\[
 \abs{\kappa(s)}\le\min\Bigl\{\abs{s},\ 2\lfloor\log_2(1/\alpha_s)\rfloor,\
 \min_{0<\beta\le\alpha_s}\bigl(2k_s(\beta)-1\bigr)\Bigr\}.
\]
The inner minimum is attained because $k_s(\beta)$ takes integer values.
Samples of mass zero are sent unchanged at worst (for $d=1$ even they are compressed to at most one
example, see Proposition~\ref{prop:dim1}), and the empty sample is sent as the empty set.
\end{theorem}

Thus the scheme has size $O_C(d)$ on every sample for which
$\ln(2/\alpha_s)\le Cd[1+\lnp(v_s/d)]$: the mass of the consistent hypotheses may be
inverse-polynomially small in the number of separated columns, with an exponent proportional to $d$.
The quantity $v_s=v_s(\alpha_s)$ enters only the analysis. The reconstructor uses neither the mass nor the separation parameter. The distinction between $v_s$ and sample size matters for the partition argument below.

For finite classes the number of separated columns has a transparent meaning.

\begin{corollary}[Finite classes on arbitrary domains]\phantomsection\label{cor:types}
Let $\cH$ be finite with $N=\abs{\cH}$ and $\VC(\cH)\le d$, $d\ge 1$, on an arbitrary domain. For a
realizable sample $s$ let $\nu_s$ be the number of distinct column types among its coordinates, where
the type of $x$ is the vector $(h(x))_{h\in\cH}$. There is a scheme with
\[
 \abs{\kappa(s)}=O\Bigl(\min\Bigl\{\nu_s,\ d\Bigl[1+\lnp\frac{\ln(2N)}{d\,\lambda_d(\nu_s)}\Bigr]\Bigr\}\Bigr)
 \qquad\text{for every nonempty realizable }s .
\]
In particular $\abs{\kappa(s)}=O(d[1+\lnp(\ln(2N)/d)])$ always.
\end{corollary}

\paragraph{Comparison.}
Table~\ref{tab:bounds} places these statements next to earlier ones. Since
$\log\log\abs{\cH}\le\log(d\log(en/d))$, the bound of
\citet{MoranShpilkaWigdersonYehudayoff2015} is $O(d2^{d}\log(d\log n))$ in terms of the domain;
Corollary~\ref{cor:regimes}(ii) and Corollary~\ref{cor:types} remove the factor $2^{d}$ and the side
information. The dependence on $n$ or $\abs{\cH}$ is useful when the corresponding set is finite. The quadratic bound applies on arbitrary domains.
Table~\ref{tab:regimes} compares the worst-case expressions as $d$ grows. For a finite class, Corollary~\ref{cor:types} gives $o(d^2)$ whenever $\ln N\le d\,e^{o(d)}$. The table concerns the length-sensitive expression alone. Section~\ref{sec:combine} shows how to retain this guarantee while imposing a second, domain-independent bound on the very same decoder.

\begin{table}[t]
\centering\footnotesize
\begin{tabular}{@{}l@{\ \ }l@{\ \ }l@{\ \ }l@{\ \ }l@{}}\toprule
Reference & Examples kept & Side bits & Depends on & $d$ only\\\midrule
Boosting & $O(d\log m)$ & yes & $d,m$ & no\\
\citeauthor{MoranShpilkaWigdersonYehudayoff2015} (\citeyear{MoranShpilkaWigdersonYehudayoff2015}) & $O(d2^{d}\log\log\abs{\cH})$ & yes & $d,\abs{\cH}$ & no\\
\citet{MoranYehudayoff2016} & $2^{O(d)}$ & yes & $d$ & yes\\
\citet{CaiEtAl2026} & $O(d^{2}\log^{2}d)$ & $O(d\log^{2}d)$ & $d$ & yes\\
Theorem~\ref{thm:finite} & $O\bigl(d\bigl[1+\ln\frac{\ln(en/d)}{1+\lnp(m/d)}\bigr]\bigr)$ & none & $d,n,m$ & no\\
\citet{Li2026} & $O(d^2)$ & $O(d^2)$ & $d$ & yes\\
Corollary~\ref{cor:both} & $O(\min\{d^2,d(1+\xi(m))\})$ & none & $d,n,m$ & yes\\
Corollary~\ref{cor:types} & $O\bigl(d\bigl[1+\lnp\frac{\ln(2N)}{d\lambda_d(\nu_s)}\bigr]\bigr)$ & none & $d,N,\nu_s$ & no\\
\bottomrule
\end{tabular}
\caption{Upper bounds for binary classes of VC dimension $d$. The last column records whether the scheme has a uniform bound depending only on $d$. Li bounds the sum of both budgets. The finite-domain rows use $\xi(m)$ from Theorem~\ref{thm:finite}.}\label{tab:bounds}
\end{table}

\begin{table}[t]
\centering\footnotesize
\begin{tabular}{@{}l@{\quad}l@{\quad}l@{}}\toprule
Domain size & Uniform expression here & Comparison to $d^2$\\\midrule
$n\le\exp(d^{O(1)})$ & $O(d\ln(2+d))$ & smaller order\\
$\ln\ln(en/d)=o(d)$ & $o(d^2)$ & smaller order\\
$\ln\ln(en/d)=\Theta(d)$ & $\Theta(d^2)$ & same order\\
$\ln\ln(en/d)=\omega(d)$ & $\omega(d^2)$ & larger order\\
\bottomrule
\end{tabular}
\caption{Growth of the expression $d\ln(2+\ln(n/d))$ before imposing the quadratic cap. The first row is a special case of the second. The table compares upper-bound formulas and gives no lower bound on optimal compression.}\label{tab:regimes}
\end{table}

\paragraph{Why the length helps.}
A natural potential for a sample $s$ is $-\ln\mu([s])$, which is at most $d\ln(en/d)$ under the
uniform prior. One stage of our construction spends $O(d)$ examples and halves this potential, up to
an additive loss of order $d\ln(em/d)$ that comes from forgetting \emph{which} examples were added
and in which order. The halving therefore stops being profitable at potential
$\Theta(d\ln(em/d))$, after about $\log_2\bigl(\ln(en/d)/\ln(em/d)\bigr)$ stages; this is the ratio
in Theorem~\ref{thm:finite}. A potential of order $d\ln(em/d)$ is exactly what a counting argument
over the $\binom mk$ subsamples of size $k=\Theta(d)$ can absorb. A long sample is thus easier in two
ways at once: it pays for a larger residual potential, and it offers more candidate keys.

\paragraph{Organization.}
Section~\ref{sec:overview} states the two technical results, a fixed-length counting theorem
(Theorem~\ref{thm:count}) and a rounding lemma that produces one deterministic reconstructor for all
lengths (Lemma~\ref{lem:round}), and derives Theorem~\ref{thm:finite} from them.
Section~\ref{sec:count} proves the counting theorem and Section~\ref{sec:round} the rounding lemma.
Section~\ref{sec:combine} proves the simultaneous bound. Theorem~\ref{thm:prior} and Corollary~\ref{cor:types} are proved in Appendix~\ref{app:prior}.
Section~\ref{sec:discussion} lists what the results do not give.

\section{Model, two technical results, and the proof of Theorem~\ref{thm:finite}}\label{sec:overview}

\paragraph{Skeleton of the proof.}
Suppressing constants, the argument has four steps. (1) \emph{One stage.} Measure a sample $s$ with
a current key $T\subseteq s$ by the potential $\Phi=-\ln\pi_T([s\setminus T])$, where the prior
$\pi_T$ depends on the key only. Adding $O(d)$ examples to the key replaces $\Phi$ by
$\Phi/2+O(d\ln(em/d))$, again with a prior that depends only on the new key
(Lemma~\ref{lem:stage}). (2) \emph{Iteration.} Starting from $\Phi_0\le d\ln(en/d)$, after
$\log_2\bigl(\Phi_0/(d\ln(em/d))\bigr)$ stages the key has $O(d)$ examples per stage and the potential
is $O(d\ln(em/d))$. (3) \emph{Counting.} A potential of this order is absorbed by spreading the key
over the $\binom mk$ subsamples of a common size $k$: the total success probability of the
$k$-subsamples of $s$ is at least $(m/k)^{k/2}$ (Theorem~\ref{thm:count}). (4) \emph{Rounding.} A
random table and a union bound turn these scores into one deterministic reconstructor for all
lengths; this needs only that $k\ln(m/k)$ exceeds a multiple of $\ln m+\ln\ln n$
(Lemma~\ref{lem:round}). The precise constants below ($128$, $\lfloor5d/2\rfloor$, $7d\lambda$, and
the right-hand side of \eqref{eq:room}) are bookkeeping for these four steps.

\paragraph{Conventions.}
Logarithms are natural unless written $\log_2$; $\lnp u=\max\{0,\ln u\}$ and $\lnp 0=0$. A
\emph{sample} is a finite set of labeled points $(x,y)\in X\times\{0,1\}$ with distinct coordinates
$x$, that is, a finite partial function; $\dom s$ is its set of coordinates and $\abs{s}$ their number. A
sample is \emph{realizable} if $s\subseteq h$ for some $h\in\cH$. For a sample $s$ we write $[s]$ for
the set of extensions of $s$, in $\cH$ when we measure it with a probability law on $\cH$ and in
$\{0,1\}^{X}$ when we measure it with a law on predictions; the meaning is always clear from the
law. $\B mq=\sum_{j=0}^{q}\binom mj$, and we use $\B mq\le(em/q)^{q}$ for $1\le q\le m$ together
with the fact that $w\mapsto w\ln(em/w)$ is increasing on $(0,m]$.

\begin{definition}\label{def:scheme}
A \emph{sample compression scheme} for $\cH$ is a pair $(\kappa,\rho)$ where $\rho$ maps every
sample to a function $X\to\{0,1\}$ and $\kappa$ maps every realizable sample $s$ to a subsample
$\kappa(s)\subseteq s$ with $s\subseteq\rho(\kappa(s))$. We call a subsample $u\subseteq s$ with
$s\subseteq\rho(u)$ a \emph{successful key} for $s$.
\end{definition}

All reconstructors in this paper end with a \emph{write-back}: after computing a prediction from the
received key $u$ they overwrite it on $\dom u$ with the received labels. Consequently $u=s$ is
always a successful key, the compressor may choose a shortest successful key, and arbitrary choices
may be made for keys that are never used.

\subsection{Counting successful keys of a fixed length}

The first result concerns samples of one fixed length $m$ on a finite domain. Instead of one
successful key per sample it provides, for every key, a \emph{distribution} over predictions such
that the total success probability over the keys of a sample is very large.

\begin{theorem}[Fixed-length counting]\phantomsection\label{thm:count}
Let $X$ be finite, $\cH\subseteq\{0,1\}^{X}$ with $\VC(\cH)\le d$, $d\ge1$, and let $\cC$ be a family
of samples of exactly $m$ points, where $m\ge d$. Suppose that there is a probability law $\pi$ on $\cH$ with
$\pi([s])\ge e^{-a}$ for some $a\ge0$ and all $s\in\cC$, and put
\[
 \lambda=\ln(em/d),\qquad L=1+\lnp\frac{a}{d\lambda}.
\]
Then for every integer $k\ge128dL$ with $m\ge2k$ there are probability laws $q_t$ on
$\{0,1\}^{X}$, one for each sample $t$ of $k$ points, such that
\begin{equation}\label{eq:score}
 \sum_{t\subseteq s,\ \abs{t}=k}q_t([s])\ \ge\ (m/k)^{k/2}\qquad\text{for every }s\in\cC .
\end{equation}
\end{theorem}

The constant $128$ is a threshold used in the proof; we made no attempt to optimize it, and it
should not be read as a statement about the optimal number of examples.

\subsection{From scores to one deterministic reconstructor}

The second result turns \eqref{eq:score} into a single deterministic table that serves all lengths
$m$ and all values of $k$ simultaneously, and, for the general Theorem~\ref{thm:prior}, all scales
of a nested sequence of partitions. For Theorem~\ref{thm:finite} only the trivial sequence of
partitions into singletons is needed.

Let $\cP_0,\cP_1,\dots$ be finite partitions of $X$, each refining the previous one, with
$n_i=\abs{\cP_i}$. For every $i$ let $\cH_i\subseteq\{0,1\}^{\cP_i}$ be a class of VC dimension at
most $d$ on the set of cells, with a probability law $\mu_i$. If a sample $s$ is constant on every
cell of $\cP_i$, its \emph{level-$i$ projection} $s_i$ is the sample on $\cP_i$ that labels every
occupied cell by the common label; $m_i=\abs{s_i}$ is the number of occupied cells.

\begin{lemma}[Rounding]\phantomsection\label{lem:round}
In the situation just described there is a map $\rho_{3}$ from samples whose length is congruent to
$3$ modulo $4$ to functions $X\to\{0,1\}$ with the following property. Let $i\ge0$, let
$k\ge128d$ be congruent to $1$ modulo $4$, and let $s$ be a sample that is constant on the cells of
$\cP_i$ and whose projection $s_i$ has $m=m_i\ge 2k$ points and satisfies
\begin{align}
 -\ln\mu_i([s_i])&\le d\,\lambda_d(m)\exp\bigl(k/(128d)-1\bigr),\label{eq:mass}\\
 k\ln(m/k)&\ge 10\ln m+8\ln(i+2)+2\ln\bigl(1+\ln(2n_i)\bigr)+2\ln8 .\label{eq:room}
\end{align}
Then $s$ has a subsample $u$ of exactly $k+2$ points with $s\subseteq\rho_3(u)$.
\end{lemma}

The same $\rho_3$ works for all admissible triples $(i,k,m)$ at once; this is what allows the
compressor to choose $k$ as a function of the sample without informing the reconstructor.

\subsection{Proof of Theorem~\ref{thm:finite}}

Let $\cP_i$ be the partition of $X$ into singletons for every $i$, so that $n_i=n$,
$\cH_i=\cH$ and $s_i=s$, and let $\mu_i=\mu$ be the uniform law on $\cH$. Let $\rho_3$ be the map of
Lemma~\ref{lem:round}. The reconstructor $\rho$ applies $\rho_3$ to keys whose length is congruent
to $3$ modulo $4$, outputs a fixed hypothesis for all other keys, and finally writes back the key.

Let $s$ be a realizable sample of $m$ points, $\xi=\xi(m)$ and $k=k(m)$. If $m<2k$ the compressor
sends $s$. Let $m\ge2k$; then $m\ge 256d$ and $\lambda_d(m)=\ln(em/d)$. By the Sauer--Shelah lemma
$\abs{\cH}\le(en/d)^{d}$, so
\[
 -\ln\mu([s])\le\ln\abs{\cH}\le d\ln(en/d)=d\,\lambda_d(m)e^{\xi}\le d\,\lambda_d(m)\exp\bigl(k/(128d)-1\bigr),
\]
which is \eqref{eq:mass}; the last step uses $k\ge128d(1+\xi)$. We verify \eqref{eq:room} with
$i=0$. Since $d\lambda_d(m)\le m/6$ for $m\ge256d$,
\[
 1+\ln(2n)\le 2+\ln(en/d)+\ln d\le 2+\lambda_d(m)e^{\xi}+m\le 3me^{\xi},
\]
so the right-hand side of \eqref{eq:room} is at most
$12\ln m+2\xi+8\ln 2+2\ln3+2\ln 8<12\ln m+2\xi+12$. Moreover $2\xi\le k/64$. The function
$k\ln(m/k)-12\ln m$ is increasing in $m$ because $k>12$, so it suffices to check
$k\ln 2\ge 12\ln(2k)+k/64+12$. This holds for $k=129$ (the left side exceeds $89.4$ and the right
side is below $80.7$), and the difference increases with $k$ because $\ln2-12/k-1/64>0$. Hence
Lemma~\ref{lem:round} yields a successful key of $k+2\le 2k-1$ points.\hfill$\blacksquare$

\begin{remark}
For $d=1$ a direct argument gives a scheme of size one for every class
(Proposition~\ref{prop:dim1}). For the class of all sets of exactly $d$ points in a domain of size
$n\ge2d$ with the uniform prior, every complete row $s$ has $\alpha_s=1/\binom nd$ and
$v_s=n$, so Theorem~\ref{thm:prior} gives $O(d)$, whereas a bound in terms of the mass alone gives
$O(d[1+\ln\ln(en/d)])$. (For this class one can of course simply send the positive points; the
example only compares the two formulas.)

The same phenomenon occurs on continuous domains. Let $X=\{1,\dots,d\}\times[0,1]$ and let $\cH$
consist of the functions $h_\theta(j,x)=\one\{x\ge\theta_j\}$, $\theta\in[0,1]^{d}$, with $\theta$
uniform; this class has VC dimension $d$. Here $\Delta((j,x),(j,y))=\abs{x-y}$ and
$\Delta((j,x),(j',y))=x(1-y)+y(1-x)$ for $j\ne j'$, and $\alpha_s$ is the product over the blocks $j$
of the gaps between the largest negative and the smallest positive sample point. If $s$ labels the
grid $\{\varepsilon,2\varepsilon,\dots,1-\varepsilon\}$ in every block, then
$\alpha_s=\varepsilon^{d}$, all pairs of sample coordinates satisfy $\Delta\ge\varepsilon$, and
therefore $v_s=\abs s=d(1/\varepsilon-1)$. Theorem~\ref{thm:prior} gives $O(d)$ uniformly in
$\varepsilon$, although $\ln(2/\alpha_s)\approx d\ln(1/\varepsilon)$ is unbounded: the fine
resolution that makes the consistent set small is paid for by the many separated columns that
witness it. (Again this particular class has an obvious scheme of size $d$.)

To see why our partition proof uses $v_s$, replace each coordinate by $R$ copies with identical columns and repeat every observation on all its copies. The length grows by a factor of $R$, while the mass and $v_s$ are unchanged. Copies have distance zero and may be assigned to the same cell at every level. They need not provide any additional independent table entries in this construction. This example leaves open what a different decoder could achieve by using the identities of copies.

\end{remark}

\section{Proof of the counting theorem}\label{sec:count}

Throughout this section $X$ is finite, $\VC(\cH)\le d$, $m\ge 2k\ge256d$ and
$\lambda=\ln(em/d)=\lambda_d(m)>4$. Probability laws ``on $\cH$'' are called \emph{priors}.

\subsection{Packing}

\begin{lemma}[Packing]\phantomsection\label{lem:packing}
Let $(\Omega,P)$ be a probability space and $\mathcal F$ a family of measurable functions
$\Omega\to\{0,1\}$ of VC dimension at most $r\ge1$. Let $0<\delta\le1$. If $f_1,\dots,f_N\in\mathcal F$
satisfy $P(f_a\ne f_b)>\delta$ for all $a\ne b$, then $N\le2(4e/\delta)^{r}$. Consequently
$\mathcal F$ contains a set of at most $2(4e/\delta)^{r}$ \emph{centers} such that every member of
$\mathcal F$ is within distance $\delta$ of a center.
\end{lemma}

\begin{proof}
This is the argument of \citet{Haussler1995} with explicit constants. We use the fact
\citep{HausslerLittlestoneWarmuth1994} that for a set $V\subseteq\{0,1\}^{b}$ of VC dimension at most
$r$ the graph joining the pairs at Hamming distance one has at most $r\abs V$ edges. If the vertices
carry nonnegative integer weights and an edge is given the smaller weight of its endpoints, then the
total edge weight is at most $r$ times the total vertex weight: apply the unweighted statement to
$\{v:\text{weight}(v)\ge\theta\}$ for $\theta=1,2,\dots$ and sum.
For completeness, split $V$ on its last coordinate and let $A,B$ be the two projected layers. Edges within the layers are bounded in total by the edge counts of $A\cup B$ and $A\cap B$ combined, since a repeated edge lies in the intersection. There are $\abs{A\cap B}$ cross edges. The union has VC dimension at most $r$, and the intersection at most $r-1$ since a shattered set there can be augmented by the last coordinate. Induction on $b$ gives $r\abs{A\cup B}+(r-1)\abs{A\cap B}+\abs{A\cap B}=r\abs V$. Empty sets, $b=0$ and $r=0$ contribute no edges.

Draw $b=\lceil4r/\delta\rceil$ independent points from $P$ and weight every element of the projection
of $\{f_1,\dots,f_N\}$ on these points by the number of $f_a$ that project to it. Consider a set of
$v$ functions that agree on the first $b-1$ points. The last point splits it into parts of sizes
$v_0,v_1$, which contribute weight $\min\{v_0,v_1\}\ge v_0v_1/v$. As $v_0v_1$ counts the
separated pairs, $\E[v_0v_1]\ge\delta\binom v2$, so the expected weight of this edge is at least
$\delta(v-1)/2$. Let $Z$ be the number of distinct projections on the first $b-1$ points. Summing
over the classes, the expected weight of the edges in the direction of the last point is at least
$\delta(N-\E Z)/2$. By symmetry the same holds for each of the $b$ directions, and the total edge
weight is at most $rN$. Hence $\delta(N-\E Z)/2\le rN/b$ and $\E Z\ge N/2$. By the Sauer--Shelah
lemma $Z\le(e(b-1)/r)^{r}\le(4e/\delta)^{r}$. The last statement follows by taking a maximal
family of pairwise $\delta$-separated members, which is finite by the bound.
\end{proof}

\subsection{One stage}

The proof of Theorem~\ref{thm:count} iterates the following statement, in which a prior may depend on
a key but on nothing else.

\begin{lemma}[One stage]\phantomsection\label{lem:stage}
Suppose that every $s\in\cC$ is assigned a subsample $T(s)\subseteq s$, and that for every sample $T$
there is a prior $\pi_T$ such that $\pi_{T(s)}([s\setminus T(s)])\ge e^{-M}$ for all $s\in\cC$.
Then there are subsamples $U(s)$ and priors $\pi'_U$, one for every sample $U$, with
\begin{equation}\label{eq:stage}
\begin{gathered}
 T(s)\subseteq U(s)\subseteq s,\qquad \abs{U(s)\setminus T(s)}\le\lfloor5d/2\rfloor,\\
 \pi'_{U(s)}([s\setminus U(s)])\ge e^{-M'},\qquad M'=\tfrac M2+7d\lambda .
\end{gathered}
\end{equation}
\end{lemma}

The point is that $\pi'_U$ depends only on $U$: not on the old key, not on the order in which the
new examples were selected, and not on $s$. The proof has three steps.

\paragraph{Step 1: a strategy tree for a given distribution of samples.}
Fix $T$, let $\cC_T=\{s\in\cC:T(s)=T\}$ and let $Q$ be a probability distribution on $\cC_T$. Put
$D=\exp(M/(2d))$, $b=\lceil d/2\rceil$ and $h=\lfloor 5d/2\rfloor$. We describe a randomized
procedure that processes a sample $S\sim Q$ and either fails or stops successfully after adding at
most $h$ examples to $T$. Its nodes are indexed by the sequence $(e_1,\dots,e_j)$, $j\le d$, of
\emph{labeled} examples $e_l=(x_l,y_l)$ added so far by ``rare point'' actions. A node carries a key
$T'$ (namely $T$ together with these examples), a prior $\pi$ (at the root, $\pi_T$) and the
conditional law, under $Q$, of the samples that reach it. Write $r_s=s\setminus T'$ for the remaining
sample.

The tree is built from $Q$, but it will be applied to \emph{every} $s\in\cC_T$, including samples with
$Q(s)=0$. We therefore adopt two conventions. A node that is reached with $Q$-probability zero is a
\emph{failure node}: every sample arriving there fails. At all other nodes the objects defined below
($\pi$, $p_x(\cdot)$, $p_x^*$, the centers and the map $c$) are determined by $Q$ and the node
alone, and every test applied to an arriving sample $s$ is evaluated with $G\sim\pi(\,\cdot\mid[r_s])$
and these fixed objects; it is thus well defined for every $s\in\cC_T$ with $\pi([r_s])>0$, whether
or not $Q(s)>0$. Neither convention changes the behaviour of the procedure on a $Q$-almost sure
set of samples.

At a node, define an auxiliary hypothesis $G$ by $G\mid S=s\sim\pi(\,\cdot\mid[r_s])$; samples with
$\pi([r_s])=0$ fail. Let
\[
 p_x(g)=\Pr\bigl(x\in\dom r_S\mid G=g\bigr),\qquad p^*_x=\sum_{g}\pi(g)\,p_x(g),
\]
with $p_x(g)=0$ if $\Pr(G=g)=0$. Note that the average $p_x^*$ is taken with respect to the
\emph{current prior} $\pi$ (this is exactly what makes $\pi_x$ below a probability law), and not with respect to the actual
marginal $P_G$ of $G$; the two differ in general, but $P_G\ll\pi$. We have $\sum_xp^*_x\le m$. If
$\sum_x p_x^*=0$ the remaining samples are $Q$-almost surely empty; in this case a sample stops
successfully at the node if $r_s=\emptyset$, with a fixed terminal prior (for which
\eqref{eq:terminal} below holds trivially), and fails if $r_s\ne\emptyset$. Otherwise call a coordinate $x\in\dom r_s$ \emph{rare} for $g$ if
$p_x(g)>Dp_x^*$.

Apply Lemma~\ref{lem:packing} to $\cH$ on the probability space $X$ with weights proportional to
$p_x^*$ and $\delta=d/(16mD)$. This gives a set of $N$ centers in $\cH$ with
\begin{equation}\label{eq:net}
 \ln N\le\ln2+d\ln\frac{64emD}{d}\le\frac M2+d(\lambda+\ln128),
\end{equation}
and a center $c(g)$ within distance $\delta$ of every $g\in\cH$. The expected number of
\emph{non-rare} coordinates of the remaining sample on which $G$ and $c(G)$ disagree is at most
\begin{align*}
 \sum_gP_G(g)\sum_{x:\,p_x(g)\le Dp^*_x}p_x(g)\one\{g(x)\ne c(g)(x)\}
 &\le D\sum_gP_G(g)\sum_xp_x^*\one\{g(x)\ne c(g)(x)\}\\
 &\le Dm\delta=\frac d{16}.
\end{align*}
A sample $s$ fails at this node if the expectation of this number under
$G\sim\pi(\,\cdot\mid[r_s])$, that is, the conditional expectation given $S=s$, exceeds $d/8$; by
Markov's inequality these samples have conditional $Q$-probability at most $1/2$. Every other sample $s$
takes one of two actions, according to the probability, under $G\sim\pi(\,\cdot\mid[r_s])$, of the
event $R_s$ that at least $d$ coordinates of $r_s$ are rare for $G$.

\emph{Rare point action, if $\Pr(R_s)\ge3/4$.} The expected number of rare coordinates is at least
$3d/4$, so at least $b$ coordinates of $r_s$ are rare with probability at least $d/(4m)$ each;
otherwise the expectation would be below $(b-1)+m\cdot d/(4m)<3d/4$. By a fixed rule choose exactly
$b$ such coordinates and add one of them, chosen uniformly at random, with its true label. If $x$ is
chosen, move to the child indexed by the labeled example $(x,s(x))$, whose prior is
\[
 \pi_x(g)=\pi(g)\,p_x(g)/p^*_x .
\]
The prior depends on the coordinate $x$ only, but the key and the law of the arriving samples depend
on the label as well, which is why children are indexed by labeled examples. The denominator is
positive: $x$ is rare for some $g\in[r_s]$ with $\pi(g)>0$, so $p_x(g)>Dp_x^*\ge0$ and
$p_x^*\ge\pi(g)p_x(g)>0$; this uses no assumption on $Q(s)$. Then $\pi_x([r_s])\ge D\,\pi\bigl([r_s]\cap\{g:x\text{ rare for }g\}\bigr)\ge\pi([r_s])\,D\,d/(4m)$,
and removing $x$ from the remaining sample can only increase the mass. After $d$ rare point actions
the procedure stops successfully. The negative logarithm of the mass of the remaining sample is
then at most $M-d\ln D+d\ln(4m/d)=M/2+d\ln(4m/d)$.

\emph{Center action, if $\Pr(R_s)<3/4$.} With probability more than $1/4$ fewer than $d$ coordinates
are rare, and with probability at most $1/4$ the number of non-rare disagreements with the center
exceeds $d/2$. Hence some $g\in[r_s]$ has fewer than $d$ rare coordinates and at most $d/2$ non-rare
disagreements with $c(g)$ on $r_s$. Fix such a $g$ by a fixed rule, add \emph{all} examples of $r_s$
on which $c(g)$ errs (fewer than $3d/2$, possibly none), and stop successfully. The terminal prior
is the uniform law on the centers of this node; it gives the new remaining sample mass at least
$1/N$. Neither $g$ nor the index of the center is recorded.

A successful run adds at most $h$ examples and consists of $j\le d$ rare point actions, followed by
a center action unless $j=d$. By \eqref{eq:net} its terminal prior $\varpi$ and final key $U$
satisfy
\begin{equation}\label{eq:terminal}
 -\ln\varpi([s\setminus U])\le M/2+d(\lambda+\ln128).
\end{equation}
A run passes at most $d$ failure tests, each of which discards at most half of the arriving mass:
tests are applied at the nodes of depth $0,\dots,d-1$ only, since a node of depth $d$ stops at once
without any test. Hence the
procedure succeeds with probability at least $2^{-d}$ over $S\sim Q$ and its internal randomness.
We call the whole object (rules, priors and centers at all nodes) a \emph{strategy tree}. Its
public structure is determined by the sequence of rare points: the terminal prior after
$(e_1,\dots,e_j)$ does not depend on the sample that produced this sequence. By the two conventions
above, $\sigma_\tau(s)$ below is well defined for every $s\in\cC_T$, and \eqref{eq:terminal} holds for
\emph{every} successful run of every $s\in\cC_T$: the two mass estimates used only the objects fixed at
the nodes and $\pi([r_s])>0$.

\paragraph{Step 2: minimax.}
For a strategy tree $\tau$ and $s\in\cC_T$ let $\sigma_\tau(s)$ be the probability that $s$ is
processed successfully. The only randomness is the uniform choice among exactly $b$ candidates at
most $d$ times, so $\sigma_\tau(s)$ is a multiple of $b^{-d}$. Let $\mathcal T$ be the set of all strategy trees
that Step~1 produces, for all distributions $Q$ on $\cC_T$ and all admissible choices of the fixed
rules; this set is defined without reference to any particular $Q$. It may be infinite, since
priors and centers vary continuously, but the map $\tau\mapsto(\sigma_\tau(s))_{s\in\cC_T}$ takes
finitely many values on it. Keeping one tree of $\mathcal T$ for each value, we obtain a
finite zero-sum game in which one player chooses a tree, the other a sample, and the payoff is
$\sigma_\tau(s)$. By Step~1 the tree player can guarantee $2^{-d}$ against every mixed strategy $Q$.
By the minimax theorem there is a distribution $\Lambda_T$ on finitely many trees with
\begin{equation}\label{eq:minimax}
 \E_{\tau\sim\Lambda_T}\,\sigma_\tau(s)\ge2^{-d}\qquad\text{for every }s\in\cC_T .
\end{equation}

\paragraph{Step 3: forgetting the history.}
Let $J=\B mh\le(2em/(5d))^{5d/2}$. When $\cC_T$ is empty, any interpretation guessing that $T$ returns a fixed prior. For a sample $U$ with more than $m$ points let $\pi'_U$ be arbitrary. For a sample $U$ with
at most $m$ points define $\pi'_U$ as the mixture of the priors
obtained by the following random \emph{interpretation} of $U$.
\begin{enumerate}[nosep,leftmargin=2em]
\item Choose uniformly a subset $V\subseteq U$ of size at most $h$ (there are at most $J$) and guess
that the old key was $T=U\setminus V$.
\item Choose $\tau\sim\Lambda_T$. Choose uniformly a subset of $V$ (at most $2^{h}$ choices), guess
that it is the set of rare points, and order its $j$ elements uniformly at random.
\item Walk down $\tau$ along this sequence. If $j<d$, treat the rest of $V$ (possibly empty) as the
output of a center action; if $j=d$, require that nothing is left. Output the corresponding
terminal prior. If the interpretation is invalid, output a fixed prior.
\end{enumerate}
Now fix $s\in\cC$ with old key $T=T(s)$. For a tree $\tau$, a successful run of $s$ with $j$ rare
points has probability $b^{-j}$, and distinct successful runs of the same $(\tau,s)$ that end in
the same key $U$ correspond to distinct interpretations of $U$. The interpretation that reproduces
a given run is selected with conditional probability at least
\[
 \frac{1}{J\,2^{h}\,j!}\ \ge\ \frac{b^{-j}}{J\,2^{h+d}},\qquad\text{because } j!\le d^{j}\le(2b)^{j}\le2^{d}b^{j}.
\]
Let $w(U)$ be the probability, over $\tau\sim\Lambda_T$ and the run, that $s$ succeeds with final key
$U$. By \eqref{eq:terminal},
\[
 \pi'_U([s\setminus U])\ \ge\ \frac{w(U)}{J\,2^{h+d}}\,\exp\bigl(-M/2-d(\lambda+\ln128)\bigr).
\]
By \eqref{eq:minimax}, $\sum_Uw(U)\ge2^{-d}$, and at most $J$ keys $U$ are possible. Let $U(s)$
maximize $w$; then $w(U(s))\ge2^{-d}/J$ and
\[
 -\ln\pi'_{U(s)}([s\setminus U(s)])\le\frac M2+d(\lambda+\ln128)+2\ln J+(h+2d)\ln 2\le\frac M2+7d\lambda .
\]
For the last inequality, $2\ln J\le5d\lambda-5d\ln(5/2)$, $(h+2d)\ln2\le(9d/2)\ln 2$ and
$\ln128+\tfrac92\ln2-5\ln\tfrac52<4<\lambda$. This proves Lemma~\ref{lem:stage}.\hfill$\blacksquare$

\subsection{Iteration and counting}

\begin{proof}[Proof of Theorem~\ref{thm:count}]
Start with $T(s)=\emptyset$, $\pi_\emptyset=\pi$ and $M=a$, and apply Lemma~\ref{lem:stage}
$j_*=\lceil\lnp(a/(d\lambda))/\ln 2\rceil$ times. Every $s\in\cC$ receives a key $U=U(s)\subseteq s$
and there are priors $\pi_U$ depending only on $U$ with
\begin{equation}\label{eq:iter}
 \abs U\le q:=hj_*\le4dL,\qquad -\ln\pi_U([s\setminus U])\le2^{-j_*}a+14d\lambda\le15d\lambda .
\end{equation}
(For the first bound, $\tfrac52(1+y/\ln2)\le4(1+y)$ for $y\ge0$.) Given a sample $t$ of $k$ points,
define $q_t$ as follows: choose $j\in\{0,\dots,q\}$ with probability $\binom mj/\B mq$, choose a
uniformly random $j$-subset $U'$ of $t$, draw a hypothesis from $\pi_{U'}$ and overwrite it on
$\dom t$ with the labels of $t$. Fix $s\in\cC$ and let $t$ be a uniformly random $k$-subset of $s$.
The probability that $U'=U(s)$ equals
\[
 \frac{\binom m{\abs U}}{\B mq}\cdot\frac{\binom{m-\abs U}{k-\abs U}}{\binom mk}\cdot\frac1{\binom k{\abs U}}=\frac1{\B mq},
\]
and in this event the output extends $s$ with probability at least $e^{-15d\lambda}$. Therefore
\begin{equation}\label{eq:count}
 \sum_{t\subseteq s,\ \abs t=k}q_t([s])\ \ge\ \binom mk\frac{e^{-15d\lambda}}{\B mq}.
\end{equation}
Let $x=\ln(m/k)\ge\ln2$. The product $\prod_{r=0}^{k-1}(1-r/m)$ shows that $\binom mk(k/m)^{k}$ is nondecreasing in $m$. Evaluating at $m=2k$ and using $\binom{2k}{k}\ge4^k/(2k+1)$ gives
$\binom mk\ge(m/k)^{k}2^{k}/(2k+1)$. Using $q\le k/32$, $d\le k/128$ and the monotonicity of
$w\ln(em/w)$,
\[
 \frac{15d\lambda+\ln\B mq}{k}\le\frac{15}{128}(x+1+\ln128)+\frac4{128}(x+1+\ln32)<0.149\,x+0.826 .
\]
Also $\ln2-\ln(2k+1)/k>0.649$ for $k\ge128$, and $0.149x+0.826<x/2+0.649$ for $x\ge\ln 2$. Inserting
these estimates into \eqref{eq:count} gives \eqref{eq:score}.
\end{proof}

\section{Proof of the rounding lemma}\label{sec:round}

For every triple $(i,k,m)$ as in the lemma, apply Theorem~\ref{thm:count} to the class $\cH_i$ on the
finite domain $\cP_i$, the prior $\mu_i$, the family of all $m$-point samples on $\cP_i$ satisfying
\eqref{eq:mass}, and $a$ equal to the right-hand side of \eqref{eq:mass}. Then
$L=k/(128d)$, so the theorem applies with this $k$ and gives laws $q^{(i,k,m)}_t$ on
$\{0,1\}^{\cP_i}$ satisfying \eqref{eq:score}.

\paragraph{A random table.}
Let $u$ be a sample of $k+2$ points of $X$, $k\equiv1\pmod 4$. For two points of $u$ consider the
first level at which they lie in different cells, and let $J$ be the maximum over all pairs; if two
points are never separated, $\rho_3(u)$ is arbitrary. Otherwise the points of $u$ lie in distinct
cells of $\cP_J$. The \emph{index} of $u$ is the triple consisting of $k$, $J$ and the set of labeled
cells of $\cP_J$ occupied by $u$. Independently for different indices, choose a pair $(i,m)$ with
$i\ge J$ and $m\ge2k$ with probability
\[
 \frac1{4(i-J+1)^{2}m^{2}}
\]
(these numbers sum to less than one; with the remaining probability the entry is arbitrary). If $k<128d$, $m>n_i$ or the triple does not satisfy \eqref{eq:room}, use a fixed output. These cases are never needed to witness success for a target. For the remaining choices of
$(i,m)$ and for each way in which the cells of the index can be refined to cells of $\cP_i$, choose a
uniformly random $k$-subset $t$ of the resulting labeled cells, draw a prediction on $\cP_i$ from
$q_t^{(i,k,m)}$ and extend it to $X$ by making it constant on the cells of $\cP_i$. The value
$\rho_3(u)$ is the function obtained for the refinement given by the actual points of $u$. The table
involves countably many indices and finitely many cells at a time, also when $X$ is uncountable.

\paragraph{Every target has many independent chances.}
Fix a \emph{target}: a triple $(i,k,m)$ and an $m$-point sample $s_i$ on $\cP_i$ satisfying
\eqref{eq:mass} and \eqref{eq:room}. Among the occupied cells choose two whose first level of
separation is maximal, and call this level $J\le i$. Then \emph{all} $m$ occupied cells lie in
distinct cells of $\cP_J$. A \emph{candidate} is a set $K$ of $k+2$ occupied cells that contains the
two chosen ones. Every candidate has maximal separation level exactly $J$, and distinct candidates
have distinct indices, so their table entries are independent. If the entry of a candidate $K$
selects $(i,m)$ and then draws a prediction extending $s_i$, then for \emph{every} sample $s$ with
projection $s_i$, any choice of one point of $s$ from each cell of $K$ is a successful key: the
prediction is correct on all points of $s$, whichever representatives were chosen.

Every $k$-subset $t$ of the occupied cells is contained in at least one candidate (since
$m\ge k+2$), and a candidate has $\binom{k+2}{2}\le m^{2}$ subsets of size $k$. By \eqref{eq:score}
the success probabilities $p_K$ of the candidates therefore satisfy
\[
 \sum_Kp_K\ \ge\ \frac{(m/k)^{k/2}}{4(i-J+1)^{2}m^{2}\binom{k+2}{2}}\ \ge\ \frac{(m/k)^{k/2}}{4(i+1)^{2}m^{4}}
 \ \ge\ 2m(i+2)^{2}\bigl(1+\ln(2n_i)\bigr),
\]
where the last step is \eqref{eq:room}. By independence, the probability that no candidate
succeeds is at most $\exp(-\sum_Kp_K)$.

\paragraph{Union bound.}
At level $i$ there are at most $(2n_i)^{m}$ samples of $m$ cells, and at most $m$ values of $k$.
The probability that some target has no successful candidate is at most
\[
 \sum_{i\ge0}\sum_{m\ge2}m(2n_i)^{m}\exp\bigl[-2m(i+2)^{2}(1+\ln(2n_i))\bigr]
 \le\sum_{i\ge0}\sum_{m\ge2}\frac1{(i+2)^{2}m^{2}}<1 ,
\]
using $(i+2)^2\ge4$ and $2m(i+2)^{2}\ge3\ln m+2\ln(i+2)$. Fix an outcome of the table for which
every target has a successful candidate. This defines a deterministic $\rho_3$ with the required
property; no randomness is shared between compressor and reconstructor.\hfill$\blacksquare$

\section{Combining two schemes without side information}\label{sec:combine}

The compressor in Theorem~\ref{thm:finite} either sends the whole sample or sends a key of length $3$ modulo $4$. This leaves room for a second scheme at two even lengths. Simply choosing the shorter of two messages would be ambiguous if the decoders could disagree on the same key. We give an explicit rule that preserves the first scheme's guarantee separately for every sample.

\paragraph{Relation to prior work.}
We adapt the run pairing and Hall matching of \citet[Section III]{Mergen2026}. Mergen separates two decoding rules by excluding alternating words from the matching. Here the two lengths distinguish the rules, so the matching can use every word. This permits a direct combination with the first decoder. The point of the proposition is the simultaneous guarantee involving $a(s)$. No optimality of the constants is intended.

\newpage
\begin{proposition}[Two reserved lengths]\phantomsection\label{prop:two}
Fix a binary class on a linearly ordered domain. Suppose the first scheme uses no side information and sends either the entire sample $s$ or an unordered labeled subsample of size congruent to $3$ modulo $4$. Let $a(s)$ be the actual size it sends. Suppose a second scheme sends at most $k$ unordered labeled examples and a symbol from a fixed alphabet $\Sigma$ of cardinality at most $2^b$, where $k,b$ are nonnegative integers with $k+b>0$. Put
\[
 M=2\left\lceil\frac{3(3k+b)}4\right\rceil .
\]
There is a deterministic scheme using only unordered labeled examples such that, for every realizable sample $s$ of size $m$,
\[
 \abs{\kappa(s)}\le\min\{m,a(s),2M\},\qquad 2M\le 9k+3b+3 .
\]
The reconstructor may be improper and has no access to $m$.
\end{proposition}

\begin{proof}
Use the same fixed order for encoding and decoding. All lists below are sorted representations of sets. Let $M$ and $2M$ designate a matching decoder and a change-point decoder, respectively. Use the first decoder at every other length. Complete undefined rules arbitrarily and always overwrite the prediction on the received coordinates with their transmitted labels. Both reserved lengths are even and positive, hence distinct. Every first-scheme key still works, including a whole sample of either reserved length. It suffices to supply a key of size at most $2M$ when $a(s)>2M$, in which case $m>2M$.

\emph{A table fixed before seeing the sample.}
A pattern of length $M$ consists of zeros, ones and blanks, with at most $k$ nonblank positions. Match each pair $(p,\sigma)$ of such a pattern and a symbol in $\Sigma$ to a distinct binary word $w$ of length $M$ agreeing at every nonblank position. To prove existence, join each pair to all agreeing words. A pattern with $j$ nonblank positions has $2^{M-j}\ge 2^{M-k}$ neighbors. For any word there is one agreeing pattern per choice of nonblank positions. Its degree is at most
\[
  2^b\sum_{j=0}^k\binom Mj
  \le \frac{2^b5^M}{4^{M-k}}\le 2^{M-k}.
\]
For the first inequality give each pattern weight $4^{M-j}$. Over all agreeing patterns, including those with more than $k$ nonblanks, the sum is $(4+1)^M$. For the second inequality, $3(3k+b)\le 2M$ gives
\[
 (5^M2^{3k+b})^3 \le (5^3\,2^2)^M=500^M\le 512^M=(8^M)^3.
\]
Thus $2^b5^M\le 8^{M-k}$. Counting edges incident to any subset on the left proves Hall's condition. Fix a matching saturating the left side. This argument also covers $k=0$ and $b=0$ individually.

\emph{Few changes.}
Prepend a virtual zero to the label sequence and count adjacent changes. When there are fewer than $2M$, retain each point whose label differs from the preceding label and pad to exactly $2M$ with arbitrary other sample points. Predict at $x$ by the label of the last retained point at or before $x$, defaulting to zero. Each change resets the prediction to the new label. Padding within a constant segment has no effect.

\emph{Many changes.}
Mark the $j\le k$ sample points returned by the second scheme, and denote its symbol by $\sigma$. We construct $M$ ordered slots. Every mark occupies its own slot. Every other slot consists of a pair of unmarked points of opposite labels, from which either one can be chosen. All points in a slot precede all points in later slots. This last condition fixes the positions of the marks before the word is chosen.

Here is a direct induction. In a remaining suffix, count changes starting from a given preceding bit. Suppose $n$ slots remain, the number of marks is at most $n$, and there are at least $2n$ changes. Initially use $n=M$ and preceding bit zero. If there are exactly $n$ marks, use them and finish. Otherwise $n>0$ and at least two points remain.
\begin{itemize}[nosep,leftmargin=2em]
\item If the first point is marked, take it. If only the second of the first two is marked, skip the first and take the second. In either case charge one slot and at most two changes, and continue after the mark with its label as the preceding bit.
\item If both are unmarked and their labels differ, use the pair as a free slot. Continue after the pair with its second label as the preceding bit. At most two changes were consumed, and the number of marks was strictly less than $n$.
\item If both are unmarked and their labels agree, discard the first point and keep the preceding bit unchanged. This preserves the change count and the slot budget.
\end{itemize}
The suffix shortens in every recursive call. The resulting slots define $p$ by entering the marked labels and leaving the free slots blank. Use the matched word for $(p,\sigma)$ to choose one point per slot. At length $M$, the sorted labels reproduce the word exactly. Invert the matching, extract the points at nonblank positions and run the second decoder with the recovered symbol. It receives its original message and therefore succeeds on $s$.

Fixed choices throughout give deterministic maps. Finally, $2M$ is the smallest multiple of four at least $9k+3b$, proving the stated rounding bound.
\end{proof}

\begin{corollary}[One decoder for both guarantees]\phantomsection\label{cor:both}
Let $C\ge 1$ be a universal constant for the total budget in \citet[Theorem~1]{Li2026}, and put $K=9C+3$.
For any binary class of VC dimension $d\ge 1$ on any domain, every first scheme as in Proposition~\ref{prop:two} admits a scheme with no auxiliary bits satisfying
\[
  \abs{\kappa(s)}\le \min\{m,a(s),Kd^2\}.
\]
In particular, under the hypotheses of Theorem~\ref{thm:finite}, one deterministic scheme satisfies
\[
 \abs{\kappa(s)}\le\min\{m,2k(m)-1,Kd^2\}
 =O\bigl(\min\{m,d(1+\xi(m)),d^2\}\bigr)
\]
for all realizable samples of size $m\ge1$. When $m\ge 2k(m)$ it also satisfies $\abs{\kappa(s)}\le k(m)+2$.
\end{corollary}

\begin{proof}
Fix a linear order on the domain. Li supplies a second scheme with budgets $k,b$ satisfying $k+b\le Cd^2$. Its fixed $b$-bit string is a symbol from an alphabet of cardinality $2^b$. If $k+b=0$, its decoder already works with the empty key. Otherwise Proposition~\ref{prop:two} gives
\[
  2M\le 9k+3b+3\le 9(k+b)+3\le (9C+3)d^2 .
\]
The decoder is fixed before the sample is chosen. Taking the first scheme to send the entire sample gives the side-information-free quadratic bound on any domain.

For the finite-domain conclusion, use the table constructed in the proof of Theorem~\ref{thm:finite}. On a sample of size $m<2k(m)$ send the entire sample. Otherwise choose a successful key of size $k(m)+2\equiv 3\pmod 4$. Writing the received labels back onto the key makes the same table work in both cases. Thus $a(s)\le 2k(m)-1$ in the first case by integrality and in the second because $k(m)\ge3$. The first part of the corollary preserves both estimates. The empty sample uses the empty key.
\end{proof}

\paragraph{Scope of the combination.}
The quadratic rate comes from Li. The contribution of the combination is the pointwise minimum with $a(s)$ under a single decoder. One could also use the unlabeled scheme of \citet[Theorem~1]{YHuang2026} by keeping the true labels and ignoring them at decoding. A variable-length string of at most $b$ bits can be encoded by $b+1$ fixed bits. The prior-dependent scheme in Theorem~\ref{thm:prior} can use positive even lengths for conditional majority, so the same reservation does not automatically apply to it.

\paragraph{Formal verification.}
The ancillary Lean~4 files use the proof of \citet[version 1.0.0]{Li2026} directly.
Theorem \texttt{TwoKeys.unordered} proves Proposition~\ref{prop:two}, including the matching, both selection rules and reconstruction from a finite set. Theorem \texttt{TwoKeys.liCap} applies Li's \texttt{quadraticAtMost} to that construction. It takes only the first scheme as a compression hypothesis. Theorem \texttt{TwoKeys.noBits} instantiates it with the whole sample and needs no input compression scheme.

For the finite-domain application, \texttt{TwoKeys.lengthCap} starts with a table that supplies successful keys of size $k(m)+2$ for $m\ge 2k(m)$, with $k(m)\ge3$ and $k(m)\equiv1\pmod4$. It verifies the extension to short samples, the combined bound and the sharper long-sample estimate. One may set $k(0)=5$ and extend $k$ by $5$ beyond the domain size. The existence of this table for our logarithmic choice of $k(m)$ is proved in the paper and remains outside the formalization. The file \texttt{Targets.lean} states the three conclusions independently of the proof modules. The verification script checks them by direct assignment and replays the combined project in the Lean~4.30.0 kernel against the pinned external libraries.

\section{Discussion}\label{sec:discussion}

\paragraph{What is not proved.}
We do not obtain an $O(d)$ bound for all classes: when the sample is short, the domain is huge and
the consistent hypotheses have tiny mass, the iterated logarithm remains. The schemes are
existential. We give no running-time guarantee for either map. The decoder is allowed to be improper, and we do not establish stability under deletion of unselected examples. In particular the argument gives no bound on recursive teaching dimension, for which
quadratic lower bounds have recently been announced \citep{BenevidesEtAl2026}. On infinite domains
we use the axiom of choice to fix the table and claim no measurability of the resulting
reconstructor.

\paragraph{Short samples and boosting.}
Theorem~\ref{thm:finite} is strongest for long samples and degrades as $m$ decreases, whereas the
classical $O(d\log m)$ bound obtained from boosting (which uses side information) is strongest for
short samples and degrades as $m$ grows. Even the pointwise minimum of these two expressions does not remove the iterated logarithm.
With $\ell=\ln(en/d)$, at $m/d\approx\ell/\ln\ell$ our bound is of order $d\ln\ell$, and so is
$d\ln(m/d)$. The remaining obstacle in our argument is the additive term of order $d\ln(em/d)$ in
Lemma~\ref{lem:stage}, the price of forgetting the history of a stage: it is what stops the halving
at potential $\Theta(d\ln(em/d))$.

\paragraph{Questions.}
Is the ratio $\ln(en/d)/\ln(em/d)$ in Theorem~\ref{thm:finite} necessary for schemes obtained by
counting keys of a common length? Can the additive loss $7d\lambda$ of Lemma~\ref{lem:stage}, which
is the price of forgetting the history of a stage, be avoided for short samples? Can the
unlabeled and proper variants be made length-sensitive in the same way?

\paragraph{Use of AI tools.}
OpenAI Codex assisted with manuscript preparation, proof analysis and the development of verification code.

\appendix

\section{Proof of Theorem~\ref{thm:prior} and Corollary~\ref{cor:types}}\label{app:prior}

We first treat $d\ge2$ and then give a direct construction for $d=1$. Assume $X\ne\emptyset$.

\subsection{Three decoding modes}\label{app:modes}

Let $(\cP_i)_{i\ge0}$ be the nested partitions constructed in Section~\ref{app:nets} below, with
classes $\cH_i$ and laws $\mu_i$. The reconstructor $\rho$ depends on the length of the received key
$u$. For $u=\emptyset$ it outputs the coordinatewise $\mu$-majority (ties broken in a fixed way).

\emph{Length $\equiv3\pmod4$: table.} Output $\rho_3(u)$ from Lemma~\ref{lem:round}.

\emph{Length $\equiv1\pmod4$: nearest cell.} To predict a point $x$, find a point of $u$ that
shares a cell with $x$ up to the highest possible level (level $-1$ if they are separated already
in $\cP_0$, and $\infty$ if they are never separated; ties are broken by a fixed rule) and copy its
label.

\emph{Even positive length: conditional majority.} If $\mu([u])>0$, output for every coordinate the
majority label under $\mu(\,\cdot\mid[u])$, with a fixed tie-breaking rule; otherwise output anything.

In all modes the labels of $u$ are written back at the end.

\begin{lemma}\phantomsection\label{lem:modes}
Let $s$ be a nonempty sample with $\alpha_s=\mu([s])>0$.
\begin{enumerate}[nosep,label=(\alph*),leftmargin=2em]
\item $s$ has a successful key of length at most $2\lfloor\log_2(1/\alpha_s)\rfloor$.
\item If, for some $i$, $s$ is constant on the cells of $\cP_i$ and $m_i<2k$ for an integer
$k\equiv1\pmod 4$, then $s$ has a successful key of length at most $2k-1$.
\end{enumerate}
\end{lemma}

\begin{proof}
(a) Start with the empty key. While the prediction from the current key $u$ errs on some point of
$s$, add such a point; this at least halves $\mu([u])$. If $s\setminus u\neq\emptyset$, add one
further point of $s$ to restore even length, and repeat; if no point is left then $u=s$, which is
successful by write-back. Since $\mu([u])\ge\alpha_s$ throughout, at most
$\lfloor\log_2(1/\alpha_s)\rfloor$ errors occur, and the final key has at most twice as many points.

(b) Take one point of $s$ from every occupied cell of $\cP_i$ and add further points of $s$ until
the length is the least number that is at least $m_i$ and congruent to $1$ modulo $4$; this number
is at most $2k-1$. If $s$ has too few points, send $s$. For every point $x$ of $s$ some point of the
key lies in the same cell of $\cP_i$, so the point selected by the nearest-cell rule lies in the
same cell of $\cP_i$ as $x$ and has the label of $x$.
\end{proof}

\subsection{Nets of columns}\label{app:nets}

Regard every coordinate $x\in X$ as the function $h\mapsto h(x)$ on the probability space
$(\cH,\mu)$. This family of functions has VC dimension less than $D=2^{d+1}$: if $D$ hypotheses
were shattered by the columns, label them by the binary strings of length $d+1$; the $d+1$ columns
that read off the bits would be shattered by these hypotheses. By Lemma~\ref{lem:packing}, for
every $i\ge0$ there is a finite set of at most $2(4e\,2^{i+2})^{D}$ columns such that every column
is within $\Delta$-distance $2^{-i-2}$ of one of them. Partition $X$ according to a nearest such
column (fixed tie-breaking) and let $\cP_i$ be the common refinement of the partitions obtained
for levels $0,\dots,i$. Then
\begin{equation}\label{eq:nets}
 \Delta(x,y)\le2^{-i-1}\ \text{ for }x,y\text{ in one cell of }\cP_i,\qquad \ln n_i\le8D(i+1)^{2}.
\end{equation}
Fix a representative column in every cell. Let $\cH_i$ consist of the functions
$C\mapsto h(\mathrm{rep}(C))$, $h\in\cH$, and let $\mu_i$ be the image of $\mu$. Then
$\VC(\cH_i)\le d$.

\subsection{Choosing the level for a sample}\label{app:level}

Let $d\ge2$. Fix a nonempty sample $s$ with $\alpha=\alpha_s>0$ and $0<\beta\le\alpha$; write
$v=v_s(\beta)$, $\xi=\xi_s(\beta)$, $k=k_s(\beta)$ and $A=\ln(2/\beta)$. Let $i$ be the least
integer with
\[
 i\ge i_0:=\lceil\log_2(v/\beta)\rceil\qquad\text{and}\qquad2^{i}\ge m_i/\beta ,
\]
where $m_i$ is the number of cells of $\cP_i$ occupied by $s$; such an $i$ exists because
$m_i\le\abs s$. For every level $i'\ge i_0$ we have $2^{-i'-1}\le\beta/(2v)\le\beta/2$. Hence by
\eqref{eq:nets} the $v$ coordinates in the definition of $v_s(\beta)$ lie in different cells, so
$m:=m_i\ge v$; and $s$ is constant on cells, since two sample points with different labels have
$\Delta\ge\alpha\ge\beta$. Comparing one sample point in each occupied cell with the
representative of the cell,
\[
 \mu_i([s_i])\ge\alpha-m2^{-i-1}\ge\alpha-\beta/2\ge\beta/2 .
\]
Moreover
\begin{equation}\label{eq:level}
 i\le1+(A+\ln m)/\ln2 :
\end{equation}
if $i=i_0$ this follows from $v\le m$, and otherwise level $i-1$ did not qualify, so
$2^{i-1}<m_{i-1}/\beta\le m/\beta$.

If $m<2k$, Lemma~\ref{lem:modes}(b) gives a key of length at most $2k-1$. Let $m\ge2k$. Then
\[
 -\ln\mu_i([s_i])\le A\le d\,\lambda_d(v)e^{\xi}\le d\,\lambda_d(m)\exp\bigl(k/(128d)-1\bigr),
\]
which is \eqref{eq:mass}. For \eqref{eq:room}, note $m\ge256d$, $\ln m\le d\lambda_d(m)$ and
$6d\lambda_d(m)\le m$; with \eqref{eq:level},
\[
 i+2\le3+\frac{d\lambda_d(m)(e^{\xi}+1)}{\ln 2}\le6d\lambda_d(m)e^{\xi}\le me^{\xi}.
\]
By \eqref{eq:nets}, $\ln(1+\ln(2n_i))\le3+d+2\ln(i+2)$. So the right-hand side of \eqref{eq:room}
is at most
\[
 10\ln m+12\ln(i+2)+2d+6+2\ln 8\le22\ln m+11+2d+12\xi\le22\ln m+11+\frac{6k}{128},
\]
using $2d+12\xi\le6d(1+\xi)$, which is where $d\ge2$ is needed. Since $k\ge 257$, the function
$k\ln(m/k)-22\ln m$ is increasing in $m$, and at $m=2k$ the inequality
$k\ln2\ge22\ln(2k)+11+6k/128$ holds for $k=257$ ($178.1>160.4$) and its slack increases with $k$.
Thus \eqref{eq:room} holds and Lemma~\ref{lem:round} gives a successful key of $k+2\le2k-1$
points.

The partitions, the laws $\mu_i$, and the reconstructor do not depend on $\beta$ or on $s$. Hence
the compressor may use the best $\beta$ (the set of candidate lengths is a nonempty set of
nonnegative integers), compare with Lemma~\ref{lem:modes}(a) and with sending $s$, and send a shortest
successful key. This proves Theorem~\ref{thm:prior} for $d\ge2$. A sample of mass zero is sent
unchanged.\hfill$\blacksquare$

\subsection{Dimension one}

Schemes of size one for classes of VC dimension one are known \citep[see][]{FloydWarmuth1995,BenDavidLitman1998}.
We include a short self-contained construction because we need it in the present form, with the
baseline given by the prior.

\begin{proposition}\phantomsection\label{prop:dim1}
Every nonempty class of VC dimension at most $1$, on an arbitrary domain and with a prior $\mu$ as in
Theorem~\ref{thm:prior}, has a scheme in which every realizable sample is compressed to at most one
labeled example, and to the empty set if all its labels agree with the coordinatewise
$\mu$-majority. In particular Theorem~\ref{thm:prior} holds for $d=1$.
\end{proposition}

\begin{proof}
Fix $h_0\in\cH$. Let $f$ be the coordinatewise $\mu$-majority, with ties decided by $h_0$, and
replace every $h$ by $h\oplus f$, so that the baseline is the zero function. For every two
coordinates $x\ne y$ some hypothesis has the pattern $00$: if one of the two majorities is strict
this follows from the union bound, and otherwise $h_0$ has this pattern. Let
$A_x=\{h:h(x)=1\}$. If a realizable sample has positive points $x,y$, then $A_x$ and $A_y$ are
comparable by inclusion; otherwise the patterns $10$ and $01$ occur besides $00$ and the pattern
$11$ witnessed by the sample, contradicting $\VC(\cH)\le1$. The compressor sends the positive point
$x$ with the smallest $A_x$, and nothing if there is no positive point. The reconstructor labels
$y$ by $1$ if and only if $A_x\subseteq A_y$; on the empty key it outputs zero. All positive points
are labeled $1$. A negative point $y$ of the sample is labeled $0$, because a hypothesis consistent
with the sample lies in $A_x\setminus A_y$. Finally undo the translation by $f$. If a point has to be
sent then $\alpha_s\le1/2$, so the length $1$ respects all three terms of the bound in
Theorem~\ref{thm:prior}.
\end{proof}

\subsection{Finite classes: proof of Corollary~\ref{cor:types}}

Identify coordinates of the same type. The quotient domain $X'$ is finite and $\cH$ becomes a
class on $X'$ with the same VC dimension. A realizable sample $s$ on $X$ induces a realizable sample
$s'$ on $X'$ with $\abs{s'}=\nu_s$. Apply Theorem~\ref{thm:prior} on $X'$ with the uniform prior and
$\beta=1/N\le\alpha_{s'}$. Two distinct types satisfy $\Delta\ge1/N>\beta/(2\nu_s)$, so
$v_{s'}(\beta)=\nu_s$, and $\ln(2/\beta)=\ln(2N)$. The compressor sends, for every type selected by
the scheme on $X'$, one point of $s$ of this type; the reconstructor passes to types, applies the
reconstructor for $X'$, and labels every coordinate by the label of its type. The key has at most
$\min\{\nu_s,2k_{s'}(\beta)-1\}$ points.\hfill$\blacksquare$

\end{document}